\documentclass[letterpaper,journal]{IEEEtran}
\usepackage{amsmath,amsfonts}
\usepackage{algorithmic}
\usepackage{algorithm}
\usepackage{array}
\usepackage{textcomp}
\usepackage{stfloats}
\usepackage{url}
\usepackage{verbatim}
\usepackage{graphicx}
\usepackage{cite}
\usepackage{booktabs}
\usepackage{subcaption}
\usepackage{tabularx}
\usepackage{xcolor}
\usepackage{soul}

\begin{document}

\title{Agentic AI for Wireless Communications Research:\\ Current State, Domain Challenges, and Future Horizons}
\author{Anass Sedrati, Meesam Jafri, Boyu Ning, Zhe Wang, Mahmoud Zaher, and Emil Bj{\"o}rnson%
\thanks{This work has been submitted to the IEEE for possible publication. Copyright may be transferred without notice, after which this version may no longer be accessible. A. Sedrati, M. Jafri, B. Ning, Z. Wang, M. Zaher, and E. Bj{\"o}rnson are with the Department of Communication Systems, KTH Royal Institute of Technology, 100 44 Stockholm, Sweden (emails: anass@kth.se,  meesam@kth.se, boydning@outlook.com, zhewang2@kth.se, mahmoudz@kth.se, and emilbjo@kth.se).}%
\thanks{AI tools were used to perform the case study and to refine the writing, but all content was conceived, reviewed, and revised by the authors.
The work was supported by SweWIN center (Vinnova, 2023-00572), Digital Futures, the SUCCESS project (Swedish Foundation for Strategic Research), and the European Union (MSCA fellowship program).}
}

\maketitle

\begin{abstract}
The rapid advancement of agentic artificial intelligence (AI) is reshaping scientific innovation. Our survey of 310 respondents, mostly working in wireless communications, shows that about three-quarters already use AI tools for research on a near-daily basis---mainly for writing, learning, and coding---while hallucinations and the erosion of research skills are their main concerns. However, moving from such assistive use toward autonomous research tools is particularly challenging in wireless communications. Current AI models remain limited in their ability to rigorously model propagation channels and radio hardware, validate designs in simulators and over-the-air testbeds, and comply with complex technology standards. 

This article maps how AI can support each stage of the wireless research lifecycle, outlines three phases of increasing agent autonomy, and identifies the infrastructure, toolsets, and execution environments needed for wireless-specific agentic workflows. In a case study, an agentic framework driven by a large language model (LLM) generates, tests, and refines finite-alphabet precoding algorithms for multiuser multiple-input multiple-output (MIMO) systems. The resulting algorithms achieve higher sum rates than the human-designed benchmark, with a fraction of its runtime, while remaining interpretable. We then distinguish ``AI-Easy'' tasks suited to automation from ``AI-Hard'' tasks that require human judgment, and examine how the role of researchers may shift from technical execution toward strategic orchestration. Finally, we discuss open challenges in validation, cost and access, and research governance.
\end{abstract}

\vspace{-2mm}

\section{Introduction and Motivation}
Artificial intelligence (AI) has become deeply embedded across wireless communications, advancing tasks ranging from physical-layer signal processing and channel modeling to resource allocation and network management. More recently, large language models (LLMs) and specialized telecom foundation models have extended these capabilities toward automated network configuration, optimization, and prediction~\cite{zhou2024large}. Yet another fundamental paradigm shift is now underway: moving beyond AI for wireless networks to using agentic AI for wireless research and development (R\&D). Rather than merely operating within communication systems, autonomous AI agents are beginning to participate in the scientific process by which these systems are conceived, modeled, designed, optimized, and validated.

This transition reflects a broader evolution in research tooling. While early generative tools served as passive assistants for code autocompletion and text editing, emerging agentic workflows combine reasoning models, external tools, and multi-agent orchestrators that can plan experiments, execute simulations, and iteratively refine their own outputs. At the autonomous extreme, end-to-end systems such as the \emph{AI Scientist} have demonstrated the ability to automate the entire AI research cycle, from hypothesis generation to manuscript drafting~\cite{lu2026towards}. However, in wireless communications, everyday practice remains in an intermediate stage assisted by AI. Our 2026 survey of 310 respondents \cite{survey}, mostly from the wireless community, confirms this picture.

Bridging the gap from passive assistance to reliable autonomy is particularly demanding in wireless engineering. Unlike purely software-based AI research, wireless R\&D is tightly bound by electromagnetic physics, hardware imperfections, and intricate standardization ecosystems. Wireless systems are also inherently multi-layered, governed by interdependent constraints and modeling assumptions, whereas current AI agents perform best on isolated, well-scoped tasks~\cite{zheng2025}. Recent evaluations such as the TeleQnA benchmark underscore this gap: general-purpose LLMs handled broad telecom questions reasonably well but showed limited proficiency in complex standards-related questions, which improved considerably when augmented with domain-specific context~\cite{maatouk2025teleqna}. Without adequate domain grounding, autonomous agents risk generating seemingly plausible yet physically impossible solutions~\cite{chopra2026}, such as non-physical channel models or unrealizable radio-frequency (RF) architectures. Emerging techniques, including retrieval-augmented generation (RAG) over 3GPP specifications~\cite{ghosh2025telcoai} and closed-loop verification against open-source wireless simulators~\cite{bjornson2026}, represent promising first steps, but they remain isolated solutions to individual tasks.

In this article, we describe our vision of a human-centered future in which agentic AI takes on the theoretically heavy yet structured tasks of wireless R\&D, including baseline derivation, simulation scripting, and iterative parameter optimization. The objective is not to replace human researchers but to elevate their role from low-level technical execution to strategic orchestration: defining meaningful research problems, imposing realistic physical and regulatory constraints, and critically validating AI-generated discoveries. In this human-in-the-loop (HITL) approach, AI agents run the iterative loops of generating, testing, and refining solutions, while researchers set the goals and decide which results are accepted.

The remainder of this article is organized as follows. Section~\ref{sec:lifecycle} maps the AI-assisted wireless research lifecycle, grounded in our community survey, and describes three phases of increasing agent autonomy. Section~\ref{sec:sota} reviews the state of the art in simulation environments, coding agents, and hardware testbed infrastructure. To demonstrate these concepts in action, Section~\ref{sec:casestudy} presents a case study in which an LLM-driven agentic framework~\cite{aoudia2026ai} autonomously generates, tests, and refines precoding algorithms for multiuser multiple-input multiple-output (MIMO) systems with finite-alphabet precoders~\cite{khorsandmanesh2026quantized}. Section~\ref{sec:boundary} then delineates the boundary between research tasks suited for automation and hard problems requiring human scientific judgment. Finally, Section~\ref{sec:challenges} examines open infrastructural, methodological, economic, and societal challenges, and Section~\ref{sec:conclusion} concludes the article.

\section{AI-Assisted Research Lifecycle \& Current Use}\label{sec:lifecycle}

We surveyed 310 online respondents in October 2026, of whom 68\% identified wireless and mobile communications as their primary research area \cite{survey}. A further 24\% reported working in related areas, including optical and quantum communications, satellite and underwater communications, communication networks and protocols, and signal processing and information theory.

The respondents were distributed across four role categories: undergraduate student (10\%), master's student (13\%), PhD student / postdoc (45\%), and faculty / industry R\&D / other (32\%). AI use was widespread in this sample. Overall, 76\% reported using AI tools for research at least daily, including 129 respondents (42\%) who used them multiple times a day. Only four respondents (1\%) reported never using AI for research. AI use was concentrated in writing, learning, and coding. The most common applications were writing and polishing (78\%), learning new material (76\%), debugging (68\%), and generating simulation code (68\%). The most frequently reported concern was AI-generated inaccuracies, particularly hallucinations (70\%), followed by the potential erosion of research skills through overreliance on AI (62\%).

\begin{figure*}[!t]
\centering
\includegraphics[width=0.90\textwidth]{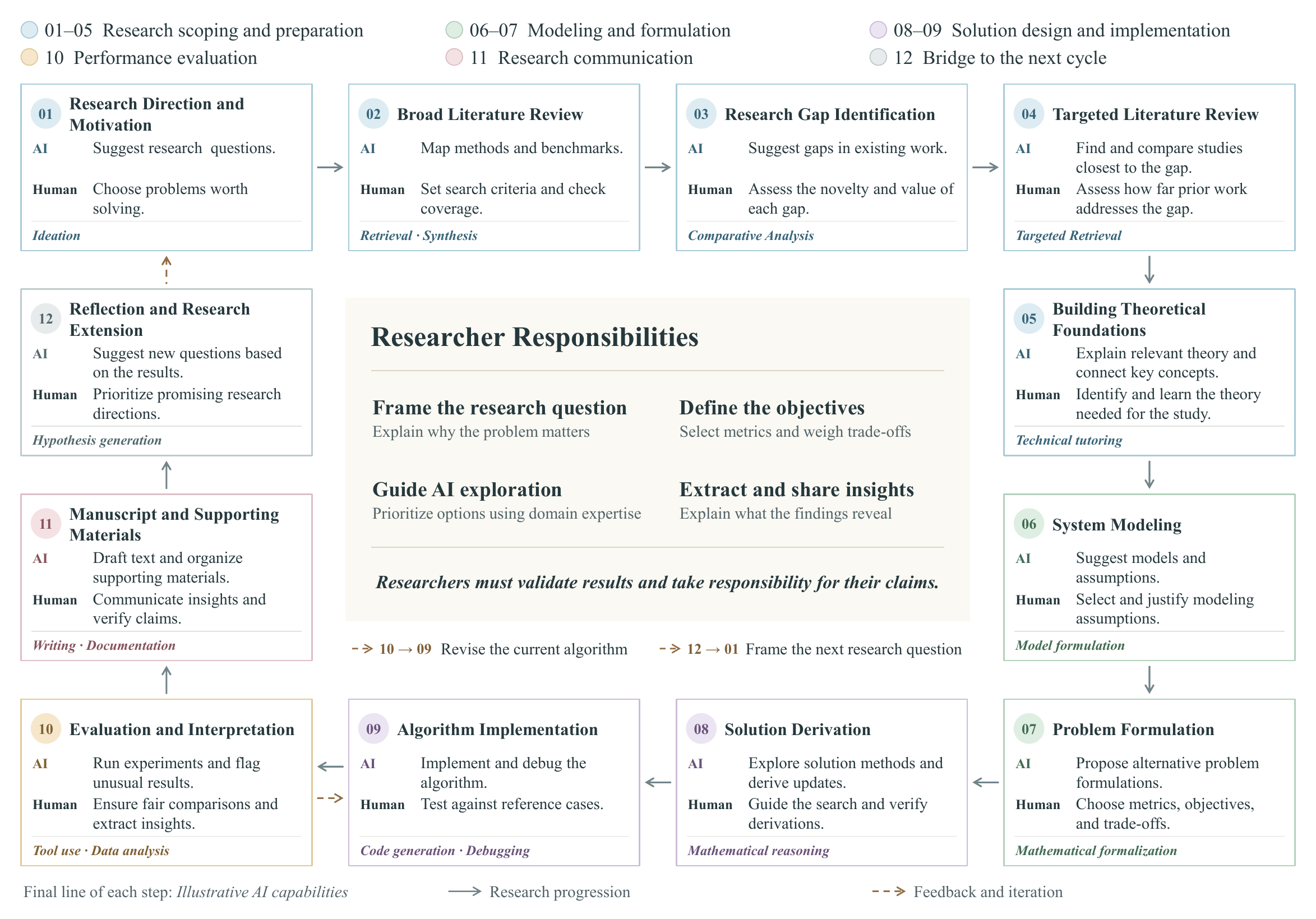}
\caption{AI-assisted wireless research lifecycle. Across the 12 steps, ``AI'' indicates how AI can assist, ``Human'' indicates what researchers do or verify, and italicized text lists examples of AI capabilities relevant to each step. The central panel highlights responsibilities that researchers retain throughout the lifecycle. Colors distinguish the five major research stages (Steps 1–11) and the transitional step (Step 12) that bridges the current and next research cycles.  Solid arrows show the main research flow, and dashed arrows show feedback loops within and between research cycles.}
\label{fig:lifecycle}
\vspace{-0.1cm}
\end{figure*}

Motivated by these survey findings, Fig.~\ref{fig:lifecycle} illustrates how AI can support five major stages of the wireless research lifecycle: 1) research scoping and preparation; 2) modeling and formulation; 3) solution design and implementation; 4) performance evaluation; and 5) research communication. In the figure, these stages are broken down into steps 01-11, while step 12 bridges to the next research cycle. For each step, the figure pairs examples of AI assistance with the decisions and checks that require researcher involvement. It also highlights the key responsibilities researchers retain throughout the lifecycle.

Although general-purpose LLMs demonstrate high proficiency in isolated tasks, such as literature retrieval, synthesis, and code generation~\cite{zheng2025}, integrating them into complex wireless research introduces a critical bottleneck.
Standard LLMs rely on static, pre-trained parametric weights and lack inherent mechanisms for continuous external validation~\cite{schick2023}. When applied to complex engineering problems without environmental feedback, these models are prone to converging on ``local refinements,'' yielding solutions that appear textually plausible yet remain mathematically limited or physically unviable in real-world wireless channels~\cite{chopra2026}. Breaking this cycle requires transitioning from passive AI queries to active, closed-loop agentic workflows. In these advanced setups, AI integrates directly with formal math proof engines (e.g., Lean 4, AlphaProof), numerical simulators, and hardware testbeds to recursively test, derive, and correct its own hypotheses.

The path of agentic AI in wireless research is currently at the inception of Phase~I. To systematically map this evolution, Table~\ref{tab:phases} categorizes the AI-assisted research lifecycle not chronologically, but by three progressive levels of agent autonomy, the required infrastructure, and the corresponding shift in human oversight.

\begin{table*}[!t]
\centering
\renewcommand{\arraystretch}{1.3}
\begin{tabularx}{\textwidth}{>{\raggedright\arraybackslash\bfseries}p{2.7cm} >{\raggedright\arraybackslash}X >{\raggedright\arraybackslash}X >{\raggedright\arraybackslash}X}
\toprule
\textbf{Phase} & \textbf{Capabilities in Wireless R\&D} & \textbf{Key Tools \& Infrastructure} & \textbf{Human Researcher Role} \\
\midrule
Phase I\newline (Emerging) & Assisted code generation, literature synthesis, and parameter tuning suggestions. & General-purpose LLMs, standard RAG, isolated simulation environments. & \emph{Manual execution \& verification:} Coding, manual tuning and hypothesis testing, and prompt engineering. \\
\addlinespace
Phase II\newline (Transitional) & Closed-loop algorithm optimization, automated testbed execution, and approximate closed-form derivations for analytically intractable problems. & Physics-informed agentic loops, over-the-air (OTA) testbed APIs, and symbolic mathematical derivation engines. & \emph{Workflow supervision:} Setting optimization goals, validating physical edge cases, and auditing agent-generated code. \\
\addlinespace
Phase III\newline (Advanced) & Autonomous discovery of non-intuitive RF designs, protocol synthesis, and self-correcting 6G/7G prototyping. & Telecom-specific foundation models, multi-agent orchestrators, and self-synthesizing network engines. & \emph{Strategic orchestration:} Problem-finding, ethical trade-off management, and cross-domain visionary leadership. \\
\bottomrule
\end{tabularx}
\caption{Evolution of the AI-Assisted Wireless Research Lifecycle by Phase}
\label{tab:phases}
\end{table*}

\section{State of the Art: Automating Execution and Simulation in Wireless Communications}\label{sec:sota}

The automation of wireless research relies on bridging high-level semantic reasoning with numerical execution. Physics-grounded software environments provide the foundation for this automation by serving as testbeds for validating algorithms. For instance, differentiable link-level platforms such as NVIDIA Sionna and PyTorch-based models enable end-to-end gradient-based learning and hardware-accelerated physical layer simulations. Additionally, discrete-event network simulators (e.g., ns-3 and OMNeT++) provide training environments for testing reinforcement learning models and autonomous network protocols. As recently argued~\cite{bjornson2026}, the integration of these open-source simulation toolboxes transforms wireless research into a verifiable domain, allowing AI agents to run tests and iteratively correct their own mistakes.

LLM-based coding agents are increasingly being used to bridge the gap between theoretical models and simulation platforms. To handle complex executions, several agents can be combined. For example, the ComAgent framework automates simulation coding~\cite{li2026}, where specialized coding agents autonomously generate scripts to configure networks, define channel parameters, and run numerical simulations. These multi-LLM architectures plan, code, and debug complex simulations, such as multi-antenna beamforming design, through continuous execution-based verification and self-reflection.

This coding capability also changes how optimization problems are solved in wireless research. In classical research workflows, researchers formulate problems and tune hyperparameters manually. In contrast, emerging agentic AI can automate parts of this process, for example, through LLM-driven search that iteratively generates, evaluates, and refines candidate algorithms~\cite{aoudia2026ai}, or by using LLMs to design reward functions for reinforcement learning~\cite{zhou2024large}. Given a problem description from the researcher, such agents can propose solution methods and tune their parameters, as the case study in Section~\ref{sec:casestudy} illustrates. This corresponds to the optimization of the closed-loop algorithm of phase II in Table~\ref{tab:phases}. Self-evolving agentic AI enhances this autonomy by continuously updating its own tools and workflows to adapt to environmental dynamics, as shown in a case study where the agent autonomously upgrades fixed to movable antenna optimization in low-altitude networks~\cite{zhao2026}. However, because autonomous agents primarily optimize for functional metrics rather than design simplicity, they frequently exhibit a tendency toward over-engineering, by generating unnecessarily complex architectures or intermediary steps where simpler, more interpretable designs would achieve comparable performance~\cite{desai2026}. Finally, these intelligent systems incorporate agentic contextual retrieval and RAG to extract multi-hop knowledge from structured 3GPP specifications and historical network logs. Such retrieval can help agents identify relevant standard requirements and guide parameter tuning~\cite{zhang2026,ghosh2025telcoai}.

Translating AI-generated designs into physical implementation faces infrastructural challenges. The foundational generative models for the design of RF circuits remain in their early stages~\cite{bjornson2026}, which makes hardware automation rely heavily on software-defined radio (SDR) platforms, which implement radio signal processing in software rather than hardware. This software-based approach gives AI agents the flexibility to dynamically test custom waveforms. However, realizing fully autonomous testbeds requires new infrastructure. Specifically, these systems depend on unified hardware-in-the-loop APIs and secure execution sandboxes to prevent invalid RF commands. Such APIs are a prerequisite for the automated testbed execution of Phase II in Table~\ref{tab:phases}. Besides, this automation relies on computing clusters capable of running electromagnetic simulations alongside multi-agent reasoning loops.

Previous studies introduce isolated frameworks for specific optimization tasks~\cite{li2026,zhao2026}. Other studies explore RAG for interactive network querying~\cite{ghosh2025telcoai}. Nevertheless, a disconnect persists between mathematical formulation, code execution, and human responsibility. The following case study illustrates how an agentic workflow can narrow this gap for a concrete design problem: human researchers formulate the problem, and an LLM-driven framework generates, implements, and evaluates candidate algorithms.

\section{Case Study: LLM-Driven Algorithm Discovery for Finite-Alphabet Precoders}\label{sec:casestudy}
To demonstrate the transition from AI-assisted research to closed-loop algorithm optimization envisioned in Phase II of Table \ref{tab:phases}, 
we provide a case study focusing on the finite-alphabet downlink precoding problem studied in \cite{khorsandmanesh2026quantized}.
Although downlink precoding is a well-studied problem in wireless communications, restricting the precoding coefficients to a finite alphabet (e.g., due to a limited fronthaul capacity between the baseband unit and array) introduces combinatorial complexity, rendering exhaustive search impractical for large system dimensions. Thus, existing approaches typically rely on heuristic algorithms with varying complexity. This makes finite-alphabet precoding a suitable case study for our LLM-driven agentic framework.
Specifically, we investigate whether an LLM-driven agentic framework can generate, implement, evaluate, and refine algorithms from a human-defined problem specification, in a HITL setup where the researchers retain responsibility for problem formulation and scientific validation. 

\subsection{System Model and Problem Formulation}
We consider a base station (BS) equipped with $M$ transmit antennas that serves $K$ single-antenna users. Let $\mathbf{P} \in \mathbb{C}^{M \times K}$ represent the precoding matrix. Owing to the limited fronthaul capacity, each entry of $\mathbf{P}$ is constrained to belong to a finite complex alphabet $\mathcal{P}$. Our objective is to maximize the sum rate subject to a transmit power budget of $q$. The corresponding optimization problem can be expressed as \cite{khorsandmanesh2026quantized}
\begin{align}\label{eq:problem}
 \underset{\mathbf{P}\,\in\,\mathcal{P}^{M\times K}}
{\operatorname{maximize}} \quad &
\sum_{k=1}^{K} \log_{2}\!\left(1+\mathrm{SINR}_{k}(\mathbf{P})\right)
\\ \nonumber 
    \text{subject to}
    \quad &
    \operatorname{tr}\!\left(\mathbf{P}\mathbf{P}^{H}\right)
    \leq q.
\end{align}
Suppose there are $b$ quantization bits per real component, so that the real and imaginary parts of each entry in $\mathbf{P}$ can take $2^b$ possible values, yielding $|\mathcal{P}|=2^{2b}$ complex-valued options. The signal-to-interference-plus-noise ratio (SINR) of the $k$th user in \eqref{eq:problem} is
\begin{equation}
\mathrm{SINR}_{k}(\mathbf{P}) = \frac{\left|\mathbf{h}_{k}^{\mathrm{T}}\mathbf{p}_{k}\right|^{2}}{\sum_{i=1,i\neq k}^{K}\left|\mathbf{h}_{k}^{\mathrm{T}}\mathbf{p}_{i}\right|^{2} + N_{0} },
\label{sinr}
\end{equation}
where $\mathbf{h}_k \in \mathbb{C}^{M \times 1}$ and $\mathbf{p}_k \in \mathbb{C}^{M \times 1}$ represent the channel and precoder of the $k$th user, respectively, and $N_{0}$ denotes the noise power. Further details on the downlink signal model, channel model, and fronthaul quantization are provided in \cite{khorsandmanesh2026quantized}.
\vspace{-2mm}

\subsection{LLM Agent–Assisted Search Framework}
To search for precoding algorithms, we employ the AI Telco Engineer (AITE) framework \cite{aoudia2026ai}, with Gemini 3.8 Flash acting as both the orchestrator and the coding agent. The search produces precoding algorithms with executable code and hyperparameter settings. We supply the LLM with the mathematical problem specification, including the sum-rate objective, finite-alphabet constraint, and transmit power constraint, together with the simulation scenario and performance evaluation criteria. 
The orchestrator proposes algorithmic approaches, and the coding agent implements and tests them in isolated workspaces. The agent can revise the code using feedback provided by the evaluator. After post-run hyperparameter tuning, AITE records algorithm implementations and configurations on a leaderboard and uses the rate–runtime Pareto front to inform the next generation. In this case study, we configured five generations, three ideas per generation, one worker process, and up to eight hyperparameter tuning trials per algorithm. Along with mean sum-rate, the framework also provides the median solver runtime.
The algorithm search is conducted over $200$ channel realizations with $M=16$, $K=4$, $b=3$, and signal-to-noise ratio (SNR) ranging from $-10$ to $20$ dB. The resulting algorithms are subsequently evaluated over a range of $0$ to $30$ dB to assess their performance, including at SNR values outside the search range.
\vspace{-2mm}
\subsection{Algorithms Identified Through LLM-Based Search}
\begin{figure}
    \centering
    \includegraphics[width=0.6\linewidth]{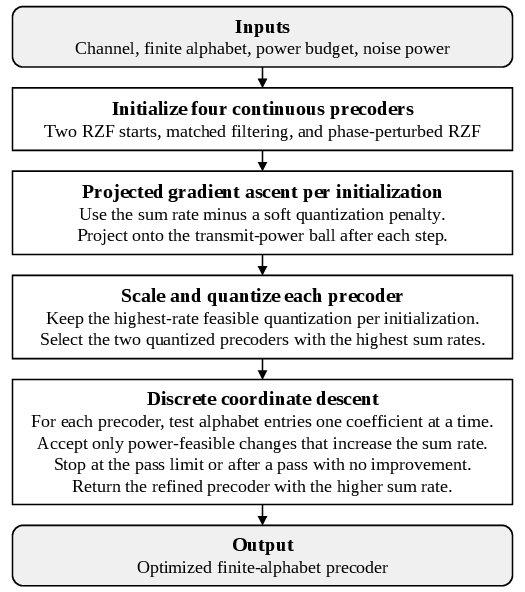}
   \caption{Flowchart of the AI-generated PGA-CD algorithm.\vspace{-0.3cm}}
\label{fig:AlgoFlowchart}
\end{figure}
The AI-assisted search produced three algorithms for precoder design that we examine in this case study.
By inspecting their code, we named them:
1) projected gradient ascent with coordinate descent (PGA-CD); 2) regularized zero-forcing with bisection (RZF-Bisection); and 3) complex-valued alternating direction method of multipliers (Complex ADMM).  Among these, PGA-CD exhibits consistently enhanced sum-rate performance, particularly at high SNRs where precise interference suppression matters the most.
Fig.~\ref{fig:AlgoFlowchart} shows the working principle of the PGA-CD algorithm in detail, illustrating how the AI agents combine different optimization techniques to address the discrete nature of the precoding problem. The algorithm first optimizes the precoding coefficients in the continuous domain and subsequently refines them over the finite alphabet. Specifically, projected gradient ascent is run from four initializations, i.e., two RZF precoders with distinct regularization parameters, a matched-filtering precoder, and a phase-perturbed RZF precoder. At each iteration, the algorithm takes an ascent step on the sum-rate objective with a soft quantization penalty and projects the updated precoder onto the transmit-power constraint set. For each initialization, the resulting precoder is quantized at several scaling factors. Then, it retains the precoder with the highest sum rate that satisfies the transmit power constraint.
Subsequently, the two highest-rate quantized precoders are refined via discrete coordinate descent, which updates one coefficient at a time and accepts a replacement only if it increases the sum rate without violating the power constraint. Finally, the refined precoder with the higher sum rate is returned.
\begin{figure*}[!t]
    \centering
    \begin{subfigure}[t]{0.32\textwidth}
        \centering
        \includegraphics[width=\linewidth]{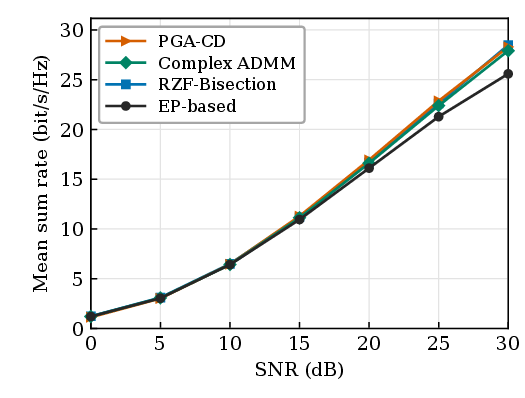}
        \caption{$M=16$ transmit antennas.}
        \label{fig:M16}
    \end{subfigure}
    \hfill
    \begin{subfigure}[t]{0.32\textwidth}
        \centering
        \includegraphics[width=\linewidth]{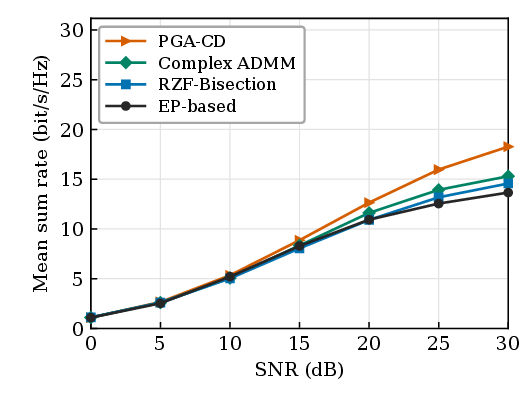}
        \caption{$M=4$ transmit antennas.}
        \label{fig:M4}
    \end{subfigure}
    \hfill
    \begin{subfigure}[t]{0.32\textwidth}
        \centering
        \includegraphics[width=\linewidth]{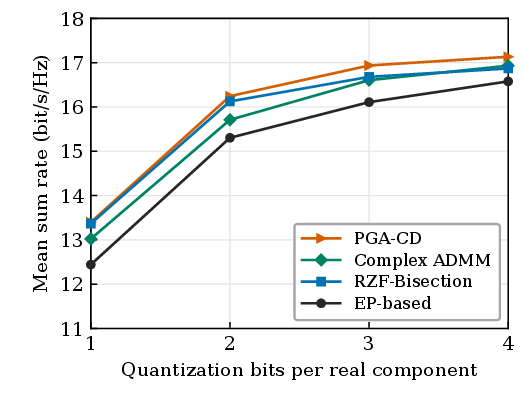}
        \caption{Quantization resolution.}
        \label{fig:Resolution}
    \end{subfigure}
    \caption{Sum-rate performance of the algorithms evaluated in the case study with $K=4$ users.}
    \label{fig:all_arrays}
    \vspace{-4mm}
\end{figure*}
\subsection{Performance Evaluation and Discussion}
Fig.~\ref{fig:all_arrays}(\subref{fig:M16}) compares the mean sum rates of the three AI-generated precoding algorithms with the expectation-propagation (EP)-based benchmark algorithm from \cite{khorsandmanesh2026quantized} for $M=16$ transmit antennas, which is the configuration used during algorithm development. At low SNRs, the four algorithms achieve similar sum rates. As the SNR increases, the AI-generated algorithms separate from the EP-based algorithm and achieve higher mean sum rates at SNRs of $20$-$30$\,dB. Fig.~\ref{fig:all_arrays}(\subref{fig:M4}) evaluates the same algorithms with $M=4$ antennas, keeping the number of users fixed at $K=4$ and without retuning the hyperparameters of the generated algorithms. The mean sum rates remain close at low SNRs, but the differences among the AI-generated algorithms become more pronounced at higher SNRs. At 30 dB, PGA-CD achieves the mean sum rate of 18.2 bit/s/Hz, exceeding the EP-based benchmark by 4.6 bit/s/Hz ($+34\%$). Thus, PGA-CD retains a clear advantage over the EP-based algorithm at an antenna count not considered in algorithm development, demonstrating good generalization. 

Fig.~\ref{fig:all_arrays}(\subref{fig:Resolution}) illustrates the impact of fronthaul quantization resolution on the mean sum rate for $M=16$ transmit antennas and $K=4$ users at an SNR of 20 dB. Increasing the number of bits per real component provides a finer set of representable precoder coefficients, giving each algorithm more flexibility in designing the precoder. All three AI-generated algorithms achieve higher mean sum-rates than the EP-based benchmark at every tested resolution, with PGA-CD attaining the highest observed mean sum rate throughout. For all four algorithms, the largest gain occurs when the resolution increases from one to two bits, whereas the gain from adding a fourth bit is less than $0.5$ bit/s/Hz. In particular, PGA-CD with three bits achieves approximately $17$ bit/s/Hz, exceeding the $16.5$ bit/s/Hz achieved by the EP-based algorithm with four bits. Thus, in the considered setup, designing a better precoding algorithm can even help lower the bit resolution.

Next, we compare the computational complexity and measured runtime of the four precoding algorithms. For fixed iteration and search budgets, the dominant computational costs of PGA-CD, Complex ADMM, RZF-Bisection, and the EP-based benchmark scale as $\mathcal{O}(MK^2(A+K))$, $\mathcal{O}(K^3+MK^2A)$, $\mathcal{O}(K^3+r^K MK^2+MK\log(MK))$, and $\mathcal{O}(K(M^3+M\sqrt{A}))$, respectively, where $A=|\mathcal{P}|$ is the complex alphabet size and $r$ is the number of retained phase rotations per user. For $M=16$, $K=4$, $20$~dB SNR, and $b=3$, the median runtime over $100$ channel realizations was $27.3$, $3.9$, $7.9$, and $753.3$~ms, respectively. PGA-CD achieved the highest mean sum rate, while Complex ADMM had the shortest median runtime.

\section{The Human Boundary: Redefining What is Hard}\label{sec:boundary}

As agentic AI becomes increasingly capable of conducting wireless communications research autonomously, a fundamental question emerges: Which research activities should be delegated to AI agents, and which should remain human-centered? 
The goal of research is to solve challenging problems to expand the common knowledge base, and AI changes what this means.
The case study demonstrates that algorithmic development and tuning can be automated.
A useful way to examine this issue is to distinguish between ``AI-Easy'' and ``AI-Hard'' problems, where the latter refers to problems that AI tools cannot solve satisfactorily, now or in the foreseeable future.
This distinction is related to the degree of ambiguity, scientific judgment, computational availability, and contextual understanding involved in addressing a problem. Building on the researcher responsibilities outlined in Fig.~\ref{fig:lifecycle}, we address this question from five complementary perspectives.

\textbf{1) Problem formulation: \emph{From well-defined tasks to open-ended research questions}:} AI agents are particularly effective at addressing problems with clearly specified objectives, constraints, and evaluation criteria. Once a research problem has been formalized in that way, agents can autonomously explore solution spaces, implement algorithms, conduct simulations, and optimize system performance. However, identifying which problems are scientifically relevant, formulating meaningful research questions, and determining what constitutes a significant contribution often require human insight. 
    Even with massive computational resources and AI, there are infinitely many problems to tackle, so one must prioritize.
    In this sense, humans should retain the central role in defining the research vision, translating broad scientific challenges into meaningful objectives, and splitting large problems or tasks into smaller sub-tasks that can be more efficiently and accurately solved by AI agents.
    
\textbf{2) Knowledge discovery: \emph{Exploiting existing knowledge vs. novel scientific insights}:} AI agents can accelerate knowledge discovery by searching and synthesizing literature, analyzing large datasets, uncovering relationships across existing studies, and interpolating across existing knowledge. Nevertheless, discovering genuinely new research directions often involves challenging established assumptions, connecting seemingly unrelated concepts, and recognizing opportunities that have not yet been explored. Human researchers therefore remain essential in ``thinking outside the box'', making new observations, providing scientific intuition, assessing the novelty and significance of potential discoveries, and recognizing new research frontiers that are not evident from existing knowledge.
    
\textbf{3) Decision-making: \emph{AI-driven optimization vs. scientific judgment}:} Many wireless research problems can be formulated as optimization tasks with well-defined objectives and constraints, making them suitable for autonomous AI-driven optimization. However, real-world research frequently involves deeply conflicting objectives and imperfect models, resulting in uncertain consequences. In such situations, determining appropriate trade-offs requires contextual understanding and scientific judgment. While AI agents can explore alternatives and provide recommendations, human researchers should establish the underlying priorities and assess the generalizability of the proposed solutions to determine whether they are meaningful beyond the assumptions of the adopted models.
    
\textbf{4) Scientific validation: \emph{Automated evaluation vs. critical assessment}:} AI agents can automate substantial parts of simulation code development for performance evaluation, benchmarking and reproducibility checks. However, obtaining favorable experimental results does not necessarily imply scientific validity. Assessing whether assumptions are realistic, conclusions are sufficiently supported, and findings are generalizable requires critical thinking and domain expertise. To this end, human researchers must maintain an essential role in analyzing methodologies, interpreting results, and identifying genuine scientific contributions.
    
\textbf{5) Accountability and research governance:} Delegating research activities to AI agents does not transfer the responsibility associated with scientific research. Acknowledgment statements of AI usage (as in this paper) do not shift accountability, but humans remain responsible for research integrity, validity of published findings, ethical compliance, privacy protection, and potential security implications. They must also take into account the economic and societal impact of the research findings before being disseminated or translated into real-world applications. As such, human oversight is not merely a safeguard against AI limitations, but a fundamental requirement for trustworthy scientific progress.

In summary, even as the capabilities of AI agents evolve, human researchers must remain at the forefront of the research process, providing scientific direction, critical judgment, interpreting findings, and ensuring accountability.
However, we can tackle bigger challenges when AI agents make parts of the work significantly easier.
\vspace{-3mm}

\section{Open Challenges and Research Directions}\label{sec:challenges}
While the use of agentic AI in wireless research is still in the early stages of Phase~I, our case study shows that Phase~II closed-loop algorithm development is already feasible for well-defined problems. Nevertheless, further progress toward Phases~II and~III should not be treated as an inevitable or inherently desirable objective. A central open question for the wireless community is not merely how to increase autonomy, but where deeper automation adds value, typically for ``AI-Easy'' tasks, and where the human-led, AI-assisted mode of Phase~I remains preferable, especially for ``AI-Hard'' tasks. Answering this question requires progress across three interconnected research dimensions: technical infrastructure and validation; cost, sustainability, and access; and the human role and research governance.
\vspace{-3mm}

\subsection{Technical Infrastructure and Validation}
Connecting AI agents to wireless simulators typically requires custom code for each new problem. Establishing standardized, well-documented APIs for wireless simulators and hardware testbeds is essential for reproducible, end-to-end validation. Formal verification frameworks that translate key proofs from communication theory into machine-checkable form would complement such simulation-based validation. Equally important are shared, domain-specific benchmark suites built around canonical problems, such as finite-alphabet precoding, that evaluate physical validity, standard compliance, generalization to unseen channels and imperfect channel state information, and algorithmic simplicity. Systematic logging of model versions, prompts, and search budgets will also be necessary to preserve reproducibility as underlying foundation models evolve. As agents gain direct access to over-the-air testbeds, they can develop telecom-specific world models, but we also need safeguards to keep their transmissions within licensed bands and regulatory power limits.
\vspace{-3mm}

\subsection{Cost, Sustainability, and Access}
Iterative agentic search can incur substantial financial, computational, and energy costs. Cost-benefit studies are needed to determine when autonomous exploration is justified relative to conventional, human-driven design, which may take longer but can reach comparable results at a lower economic and environmental cost. Reporting resource expenditure alongside technical metrics would clarify where automation adds the greatest value, how often retraining is needed, and help keep AI-assisted R\&D aligned with sustainability goals.

These costs also raise questions about access. Research capacity may come to depend more on access to compute and commercial models than on the size of the researcher
team, since a larger computing budget lets an agentic search explore more designs. Teams without such resources could see their work outpaced or rendered obsolete by better-equipped teams, widening the gap between well-funded and less-resourced institutions and regions, as well as between universities and industry. Even universities that can afford these tools may become customers of industrial laboratories that compete with them and control the price, versions, and availability of AI models. Important directions therefore include open models with integrated telecom domain knowledge that perform well on wireless research tasks, shared computing resources for academia, and studies of whether and how unequal access to agentic tools changes who can contribute new algorithms, including to standardization.

\subsection{Human Role and Research Governance}
In our survey, 62\% of of respondents expressed concern that overreliance on AI could erode core research skills. As agentic systems mature, researchers' trust, adoption habits, and perceptions of autonomy are likely to shift. Longitudinal, task-specific surveys will therefore be needed to track how wireless researchers delegate work, where they perceive the highest value or risk, which skills they see as essential, and how their intentions evolve across career stages. Alongside these empirical studies, the community must define common norms on how research education, especially doctoral training, should adapt to preserve mathematical and physical intuition, specify problems precisely, verify AI-generated results, identify where HITL checkpoints should be mandated, and establish governance frameworks that uphold scientific accountability. AI-discovered algorithms also raise the questions of inventorship and credit, which matter in a field where standard-essential patents carry significant commercial weight.

Ultimately, the objective of agentic AI in wireless research should not be to pursue full autonomy for its own sake, but to build an open, equitable, and human-centered research environment that strengthens human judgment and allows researchers to focus on the most important scientific questions.

\section{Conclusion}\label{sec:conclusion}
This article examined how agentic AI is impacting wireless communications research and how it may change the role of human researchers in the future.  We mapped how AI can support each stage of the research lifecycle and described three phases of increasing agent autonomy. Our review of existing work showed that simulators, coding agents, retrieval over standards, and testbeds provide the building blocks for agentic workflows, but that these remain largely disconnected. The case study illustrated that, once researchers formulate a well-defined problem, an LLM-driven framework can generate, test, and refine algorithms that solve it.
This does not make future research trivial, but it changes which problems are considered scientifically challenging.
Identifying new directions, making subjective trade-offs, validating results in realistic scenarios, and taking responsibility for them remain human tasks. Deciding where deeper automation adds value will require shared interfaces and benchmarks, attention to cost and access, and new approaches to research training and governance. Our findings suggest that, at least for now, the value of agentic AI lies less in replacing wireless researchers than in shifting their effort toward asking the right questions, setting realistic constraints, and judging the answers.




\bibliographystyle{IEEEtran}
\bibliography{references}

\vfill

\end{document}